\documentclass[11pt,a4paper]{article}
\usepackage[T1]{fontenc}
\usepackage{lmodern}
\usepackage{microtype}
\usepackage{amsmath,amssymb,amsthm}
\usepackage{geometry}
\usepackage{hyperref,aliascnt}
\usepackage[nameinlink,noabbrev,capitalise]{cleveref}
\crefformat{equation}{#2(#1)#3}
\crefmultiformat{equation}{#2(#1)#3}{ and #2(#1)#3}{, #2(#1)#3}{ and #2(#1)#3}
\hypersetup{hidelinks,pdfauthor={Oren Elisha},pdftitle={Bayesian Wavelets: Target-Connected Multiresolution Approximation of Bayesian Networks}}
\theoremstyle{plain}
\newtheorem{theorem}{Theorem}[section]
\newaliascnt{proposition}{theorem}\newtheorem{proposition}[proposition]{Proposition}\aliascntresetthe{proposition}
\newaliascnt{corollary}{theorem}\newtheorem{corollary}[corollary]{Corollary}\aliascntresetthe{corollary}
\theoremstyle{definition}
\newaliascnt{definition}{theorem}\newtheorem{definition}[definition]{Definition}\aliascntresetthe{definition}
\newaliascnt{assumption}{theorem}\newtheorem{assumption}[assumption]{Assumption}\aliascntresetthe{assumption}
\crefname{assumption}{Assumption}{Assumptions}
\crefname{proposition}{Proposition}{Propositions}
\crefname{corollary}{Corollary}{Corollaries}
\crefname{definition}{Definition}{Definitions}
\Crefname{assumption}{Assumption}{Assumptions}
\Crefname{proposition}{Proposition}{Propositions}
\Crefname{corollary}{Corollary}{Corollaries}
\Crefname{definition}{Definition}{Definitions}
\newcommand{\PA}{\mathrm{PA}}
\newcommand{\pa}{\mathrm{pa}}
\newcommand{\EE}{\mathbb E}
\newcommand{\norm}[1]{\lVert#1\rVert}
\newcommand{\Dv}[2]{D\!\left(#1\,\middle\|\,#2\right)}
\begin{document}
\title{\bfseries Bayesian Wavelets\\[5pt]
\large Target-Connected Multiresolution Approximation\\ of Bayesian Networks}
\author{Oren Elisha\\[4pt]
\small Pragmatic Tech Innovations\\[2pt]
\small \texttt{oren@pti.ai}}
\date{}
\maketitle
\setlength{\abovedisplayskip}{7pt plus 2pt minus 2pt}
\setlength{\belowdisplayskip}{7pt plus 2pt minus 2pt}
\begin{abstract}
A natural question in the approximation of Bayesian networks is which
dependencies to retain and which to discard. We study how the structure of
the network affects this choice, both in approximating the joint
distribution and in predicting a particular variable.

In this paper we introduce Bayesian Wavelets, a multiresolution
decomposition of the joint log probability of a Bayesian network. Given an
edge budget, we construct successive approximations backward from the
target, reconstructing the conditional probability tables and tracing the
effect of each local refinement on prediction.

A better approximation of the joint distribution can lead to worse
predictions. The analysis shows how network structure governs this
phenomenon and relates predictive error to the magnitudes of the
propagated Bayesian Wavelets. Applied to new observations, these
same wavelets measure how pruning an entire branch affects prediction.
\end{abstract}

\section{Introduction}\label{sec:intro}

A basic problem in nonlinear approximation is to represent a function
by a small number of significant terms. For example, in a wavelet
expansion the norm of each wavelet measures the size of the
corresponding refinement. Geometric wavelets extend this approach to
adaptive partitions of multivariate domains \cite{dekel2005}.
Such constructions relate smoothness to rates of nonlinear approximation
in anisotropic function spaces \cite{dekel2022}. Tree partitions also give sparse
approximations of random forests \cite{elishadekel2016} and gradient
boosting models \cite{dekelelishamorgan2018}.

A joint probability mass function also admits a natural sequence of
refinements when it is represented by a Bayesian network
\cite{koller2009,lauritzen1996,pearl1988}. Fixing the values of some
parents of a variable defines a cell in the space of parent configurations. Revealing another parent subdivides each cell.
We call the difference between successive log conditional probabilities
a \emph{Bayesian Wavelet}. Summing these differences and the log
marginal probabilities over the network recovers the joint log probability.

This expansion leads to two related approximation problems. The first
concerns the approximation of the joint distribution by a network with
fewer dependencies. For a prescribed set of edges, the original
distribution determines the conditional tables that minimize relative
entropy. The second concerns the choice of edges when the objective is
to predict a particular variable from observations of its ancestors.

The distinction is already apparent in a chain of three variables,
the first observed and the last to be predicted. Restoring the last
edge alone leaves the prediction unchanged. Averaging over the
unobserved middle variable still gives the marginal distribution of
the target, however strong the dependence between the last two
variables. Yet the observation cannot influence the prediction
without this edge.

The construction therefore proceeds backward from the target.
Each new edge extends or refines a path to it.
The local Bayesian Wavelet measures the change in the conditional
table at the child. Its propagated counterpart measures the resulting
change in prediction, which may be zero. The exact relation between
the two accounts for all retained paths from the child to the target.

The predictive error consists of two terms. The first measures the
information lost by disconnecting observations from the target.
The second measures the distortion in the conditional distribution
of the target given the observations that remain connected. Even
when each table is optimal for the retained parents, removing edges
can change the distribution of the unobserved variables over which
the prediction is averaged.

When each ancestor has a unique directed path to the target, the
distortion vanishes under the original distribution. The problem
then reduces to selecting the most informative observations subject
to the cost of connecting them to the target. In this case the
predictive error also admits upper and lower bounds in terms of the
squared norms of the propagated Bayesian Wavelets. Normalization of
conditional probabilities plays a role analogous to that of
orthogonality in classical wavelet approximation.

The unique path condition is essential for a general guarantee that
restoring an edge cannot worsen prediction. Suppose the target and
each ancestor have at least two possible values. If two paths from
an ancestor rejoin, there are strictly positive network distributions
and choices of observations for which restoring a single edge improves
the joint approximation in relative entropy but increases the expected
log loss at the target.

A further distinction arises when the network is estimated from data.
A dependency that improves the approximation of the fitted distribution
may reflect sampling noise and impair prediction on new data.
The propagated Bayesian Wavelets provide a criterion for assessing
the effect of pruning an entire branch using independent observations
of the inputs and target alone.

\paragraph{Related work.}
The classical problem of approximating a joint law by a tree
\cite{chowliu1968} gives equal standing to all variables.
When prediction concerns a single variable, the choice of edges
depends on the query. This distinction underlies the use of conditional
likelihood in classifier design \cite{grossman2004} and the recovery
of deleted edges for specific queries \cite{choidarwiche2008}.

Removing weak dependencies can simplify inference
\cite{choichandarwiche2005,choidarwiche2006variational,kjaerulff1994,vanengelen1997}.
The effect of deleting an edge depends on how the remaining
table entries are chosen \cite{renooij2010}. Leonelli and Smith
\cite{leonellismith2025} use total variation to measure edge strength
and the influence of one variable on another. Here we reconstruct
the conditional tables from the original distribution and compare,
for each restored edge, the decrease in joint relative entropy with
the change in predictive log loss.

The backward construction is related to that of situation-specific
networks \cite{mahoneylaskey1998} and to the selection of informative
observations \cite{krauseguestrin2005,krauseguestrin2009}. Here the
cost of connecting an observation depends on the edges already
retained, since paths to the target may share edges.

\section{Bayesian Wavelets}
\label{sec:model}

\subsection{The network and the two distributions}
Let $G=(V,E)$ be a finite directed acyclic graph (DAG).
Vertex $i\in V$ represents a finite-valued variable $X_i$.
An edge $(u,v)\in E$ points from parent $u$ to child $v$.
For $J\subseteq V$, write $X_J=(X_j)_{j\in J}$ and let $x_J$ denote
a value of this vector. Write $\PA_i$ for the vector of parent
variables of $X_i$ and $\pa_i$ for its values.

\begin{assumption}\label{asm:positive}
The joint distribution $P$ of $X=(X_i)_{i\in V}$ is strictly
positive and factorizes over $G$,
\begin{equation}\label{eq:DF}
 P(x)=\prod_{i\in V}P(x_i\mid\pa_i).
\end{equation}
\end{assumption}

For fixed $\pa_i$, the probabilities $P(x_i\mid\pa_i)$ as $x_i$ varies
form one \emph{row} of the conditional probability table (CPT) at $i$.

The approximations are constructed from $P$ and evaluated under $P'$.
For a known network, $P'=P$. For a fitted network, $P$ remains fixed
and $P'$ is the population law or the empirical law of an independent
sample. It may have zeros and need not factorize over $G$.
Evaluating a fixed predictor requires only the joint law of the
target and observations under $P'$. A divergence between full
networks requires a law on all variables. All logarithms are natural.

\subsection{Approximation and detail}
Order the $m_i$ parents of vertex $i$ as $u_1,\ldots,u_{m_i}$.
Revealing one parent at a time gives the approximations
\begin{equation}\label{eq:phi}
 \phi_{i,0}=\log P(x_i),\qquad
 \phi_{i,k}=\log P(x_i\mid x_{u_1},\ldots,x_{u_k}),
 \quad 1\le k\le m_i.
\end{equation}
The corresponding Bayesian Wavelet is the difference
\begin{equation}\label{eq:psi}
 \psi_{i,k}=\phi_{i,k}-\phi_{i,k-1}
 =\log\frac{P(x_i\mid x_{u_1},\ldots,x_{u_k})}
                {P(x_i\mid x_{u_1},\ldots,x_{u_{k-1}})}.
\end{equation}
This log ratio is the conditional information density of $X_i$ and its new
parent given the preceding parents. For $k=1$ the denominator is $P(x_i)$.

\paragraph{The cells of the partition.}
Fix $x_i$. Let $a$ give the values of the first $k-1$ parents.
The parent configurations with these values form a cell $\Omega_a$.
Fixing $X_{u_k}=z$ defines a subcell $\Omega_{a,z}$ with indicator
$\mathbf 1_{\Omega_{a,z}}$. Since later parents do not enter the difference,
\[
 \psi_{i,k}(x_i,\pa_i)=
 \sum_z \mathbf{1}_{\Omega_{a,z}}(\pa_i)
 \bigl[\phi_{i,k}(x_i,a,z)-\phi_{i,k-1}(x_i,a)\bigr],
 \qquad \pa_i\in\Omega_a .
\]
Each summand has the local difference form of a geometric wavelet
\cite{dekel2005,elishadekel2016}. One edge contributes the entire
collection over $x_i,a,z$ and counts as one term. Let $P(z\mid a)$
denote the conditional probability of the new parent's value.
By the law of total probability,
\begin{equation}\label{eq:coarsen}
 e^{\phi_{i,k-1}(x_i,a)}
 =\sum_z P(z\mid a)\,e^{\phi_{i,k}(x_i,a,z)} .
\end{equation}
Thus the averaging precedes the logarithm. At each vertex the
differences telescope to give
$\log P(x_i\mid\pa_i)=\phi_{i,0}+\sum_{k=1}^{m_i}\psi_{i,k}$.
Summing over all vertices and using the factorization \cref{eq:DF},
we obtain the joint expansion
\[
 \log P(x)=\sum_i\log P(x_i)+\sum_i\sum_{k=1}^{m_i}\psi_{i,k}(x).
\]

Dividing \cref{eq:coarsen} by $P(x_i\mid a)$ and using the definition
of the Bayesian Wavelet in \cref{eq:psi} yields the cancellation property
\[
 \sum_z P(z\mid a)\bigl(e^{\psi_{i,k}(x_i,a,z)}-1\bigr)=0.
\]
For fixed $x_i$, the probabilities $e^{\phi_{i,k}}$ are successive
conditional expectations of $\mathbf 1_{\{X_i=x_i\}}$ under $P$.
Their increments are orthogonal \cite{doob1953,williams1991}.
The differences of the logarithms need not be orthogonal.

\paragraph{Wavelet norms.}
Write $\EE_{P'}$ for expectation under $P'$ and
$\norm{f}_{2,P'}=(\EE_{P'}|f|^2)^{1/2}$. To compute the norm of a
fixed local wavelet, only the joint probabilities $P'(x_i,a,z)$ of
the child and its first $k$ parents are needed,
\[
 \norm{\psi_{i,k}}_{2,P'}^2
 =\sum_{x_i,a,z}P'(x_i,a,z)
 \bigl|\phi_{i,k}(x_i,a,z)-\phi_{i,k-1}(x_i,a)\bigr|^2.
\]
The norm measures how much the log probabilities change. The mean
$\EE_{P'}\psi_{i,k}$ measures the reduction in expected log loss.
By Cauchy--Schwarz the absolute mean is at most $\norm{\psi_{i,k}}_{2,P'}$.
Under $P$ the mean has a direct information-theoretic interpretation.
With $H_P$ denoting entropy under $P$, the conditional mutual information
$I_P(X_i;X_u\mid W)=H_P(X_i\mid W)-H_P(X_i\mid W,X_u)$ measures
the reduction in uncertainty when $X_u$ is added to a vector $W$.
The first identity below follows by taking expectations in
\cref{eq:psi} under $P$, the second by the chain rule for mutual
information \cite{cover2006}.
\begin{align*}
 \EE_P\psi_{i,k}&=I_P(X_i;X_{u_k}\mid X_{u_1},\ldots,X_{u_{k-1}}),\\
 \sum_{k=1}^{m_i}\EE_P\psi_{i,k}&=I_P(X_i;\PA_i).
\end{align*}
Thus under $P$ the mean is nonnegative and vanishes precisely when
the wavelet vanishes. Under $P'$ the mean can be negative.

\subsection{Truncation}
Retain an initial segment of the ordered parents at each vertex.
Let $S\subseteq E$ be the retained edges and $S_i=\{u:(u,i)\in S\}$
the indices of the retained parents of $i$.
Multiplying the resulting CPTs gives the normalized distribution
\begin{equation}\label{eq:QS}
 Q_S(x)=\prod_i P(x_i\mid x_{S_i}).
\end{equation}
For laws $P,Q$ write $D(P\|Q)=\EE_P\log(P/Q)$ for the
Kullback--Leibler (KL) divergence. The log ratio $\log(P/Q_S)$
is the sum of the discarded wavelets. Thus for any evaluation
law $P'$ on all variables,
\begin{align}
 \Dv{P'}{Q_S}-\Dv{P'}{P}
   &=\sum_i\sum_{k>|S_i|}\EE_{P'}\psi_{i,k},\label{eq:prefixbound}\\
 \left\|\log\frac{P}{Q_S}\right\|_{2,P'}
   &\le\sum_i\sum_{k>|S_i|}\norm{\psi_{i,k}}_{2,P'}.\notag
\end{align}
The first relation follows by averaging, the second by the triangle inequality.

\section{Reconstructing the conditional tables}\label{sec:projection}
For example, if only the second of two parents is retained, the
corresponding wavelet becomes the difference between the log conditional
probability given that parent alone and the log marginal probability.
For an arbitrary set of retained edges $S\subseteq E$, let $G_S=(V,S)$
and let $T_i$ index the omitted parents of vertex $i$.
The table in \cref{eq:QS} is obtained by averaging the original rows,
\begin{equation}\label{eq:cptconstruct}
 P(x_i\mid x_{S_i})=
 \sum_{x_{T_i}}P(x_i\mid x_{S_i},x_{T_i})P(x_{T_i}\mid x_{S_i}).
\end{equation}
To \emph{pool} the rows in this way, use both probabilities and weights
from $P$. Equivalently, sum the family marginal $P(X_i,\PA_i)$ over
the omitted parents and normalize each row. Ordering the retained
parents first gives the truncation of \cref{sec:model}.

Let $e=(u,v)$ be an omitted edge and put $S^+=S\cup\{e\}$.
Only the table at $v$ changes. The corresponding local wavelet is
\begin{equation}\label{eq:edgedetail}
 \psi_e(S)=\log\frac{P(X_v\mid X_{S_v},X_u)}{P(X_v\mid X_{S_v})}.
\end{equation}
This is \cref{eq:psi} with $k=|S_v|+1$, listing the parents in $S_v$ first and $u$ next.

In \cref{eq:klpyth} the weight of each row is $P(x_{S_i})$.
In general, row divergences are averaged under the law indicated
by the expectation, omitting rows of zero weight.

\begin{proposition}[KL projection on a fixed graph]\label{prop:kl}
For every strictly positive distribution $Q$ factorizing over $G_S$,
\begin{equation}\label{eq:klpyth}
 \Dv P Q=\Dv P{Q_S}
+\sum_i\EE_P
\Dv{P(X_i\mid X_{S_i})}{Q(X_i\mid X_{S_i})}.
\end{equation}
Hence $Q_S$ uniquely minimizes joint forward KL on $G_S$, with
\begin{equation}\label{eq:exactkl}
 \Dv P{Q_S}
 =\sum_i I_P(X_i;X_{T_i}\mid X_{S_i}).
\end{equation}
Adding $e=(u,v)\in E\setminus S$ reduces this divergence by $I_P(X_v;X_u\mid X_{S_v})$.
\end{proposition}

\begin{proof}
Take expectations in $\log(P/Q)=\log(P/Q_S)+\log(Q_S/Q)$ under $P$.
By the factorizations \cref{eq:DF,eq:QS}, the first expectation
on the right is the sum in \cref{eq:exactkl} and the second is
the sum of row divergences in \cref{eq:klpyth}.
Every row has positive weight, so the sum in \cref{eq:klpyth}
vanishes exactly when all rows of $Q$ agree with those of $Q_S$.
The last claim follows by the chain rule.
\end{proof}

For a topological ordering of $G$, \cref{eq:exactkl} also follows
from the general projection formula of Friedman et al.\
\cite[Proposition~3.2]{friedman2001} by the local Markov property.
For a fixed edge set, reconstructing from $P$ gives the same
tables in any order, although removing a parent can change the norms
and ranking of the remaining wavelets.

Choosing an admissible edge of largest local norm at each step is
deterministic once the law and tie-breaking rule are fixed. This greedy
choice need not attain the minimum predictive error found by the exact
search in \cref{sec:algorithm}.

\subsection{When does pruning improve the approximation?}\label{sec:prune}
Revealing a parent splits each coarse row into finer rows.
Fitting these separately can increase the error even for an informative parent.

\begin{proposition}[Gain from a refinement]\label{prop:gain}
Let $q(X_v\mid W)$ and $r(X_v\mid W,X_u)$ be positive conditional
probability tables for predicting $X_v$ from a vector $W$ before
and after observing $X_u$, respectively. Then
\begin{align}
 \EE_{P'}\log\frac{r(X_v\mid W,X_u)}{q(X_v\mid W)}
 &=I_{P'}(X_v;X_u\mid W)\notag\\
 &\quad+\EE_{P'}\Dv{P'(X_v\mid W)}{q(X_v\mid W)}\notag\\
 &\quad-\EE_{P'}\Dv{P'(X_v\mid W,X_u)}{r(X_v\mid W,X_u)}.
 \label{eq:split}
\end{align}
If $P'$ is defined on all variables, the two tables in
\cref{eq:edgedetail} give
\begin{equation}\label{eq:localgain2}
 \EE_{P'}\psi_e(S)=\Dv{P'}{Q_S}-\Dv{P'}{Q_{S^+}}.
\end{equation}
\end{proposition}

\begin{proof}
Insert $P'(X_v\mid W,X_u)$ and $P'(X_v\mid W)$ in the ratio on the support
of $P'$ and take logarithms. Taking expectations gives the conditional
mutual information and the two conditional divergences in \cref{eq:split}.
For \cref{eq:localgain2}, the factorization \cref{eq:QS} shows that
all factors except the one at $v$ cancel, leaving the log ratio in
\cref{eq:edgedetail}.
\end{proof}

Pooling lowers expected local log loss precisely when the increase
in average KL error due to splitting exceeds the information gained.
For instance, suppose $X_v$ and $X_u$ are conditionally independent
given $X_{S_v}$ under $P'$ and the pooled table is correct. Any change
on a set of positive $P'$-probability then gives $\EE_{P'}\psi_e(S)<0$.
For the tables in \cref{eq:edgedetail} with $P'=P$ both row errors vanish.

\section{Local and target details}\label{sec:target}
Let $Y=X_y$ be the target and $Z$ the vector of observations at
some of its strict ancestors, the vertices with a directed path
of positive length to $y$. For observed indices $R$, let $X_R$ be the corresponding part of $Z$.

\begin{definition}[Target-connected model]\label{def:connected}
An edge set $S$ is \emph{$Y$-connected} when every retained
edge in $G_S$ lies on a directed path ending at the target vertex $y$.
Write $A(S)$ for the active vertices, namely $y$ and all vertices
with a directed path to $y$ in $G_S$. In particular $A(\varnothing)=\{y\}$.
\end{definition}
For a $Y$-connected $S$, put $A=A(S)$. Every vertex outside $A$
is isolated, so
\begin{equation}\label{eq:activefact}
 Q_S(x)=Q_S(x_A)\prod_{i\notin A}P(x_i).
\end{equation}
For $e=(u,v)\in E\setminus S$ with $v$ active, list $S_v$ first and $u$ next,
so $k=|S_v|+1$. At the target, sum out all variables except $Y,Z$ before
taking logarithms.
\begin{center}
\small\renewcommand{\arraystretch}{1.18}
\begin{tabular}{@{}lll@{}}
\hline
 & Approximation & Bayesian Wavelet\\
\hline
Local & $\phi_{v,k-1}=\log P(X_v\mid X_{S_v})$ &
$\psi_e(S)=\phi_{v,k}-\phi_{v,k-1}$\\
Target & $\phi^Y(S)=\log Q_S(Y\mid Z)$ &
$\psi_e^Y(S)=\phi^Y(S^+)-\phi^Y(S)$\\
\hline
\end{tabular}
\end{center}
The propagated wavelet $\psi_e^Y(S)=\log[Q_{S^+}(Y\mid Z)/Q_S(Y\mid Z)]$
has mean equal to the reduction in excess expected log loss.
\begin{align}
 \mathcal L(S)&=\EE_{P'}\log\frac{P'(Y\mid Z)}{Q_S(Y\mid Z)},\label{eq:targetloss}\\
 \mathcal L(S)-\mathcal L(S^+)&=\EE_{P'}\psi_e^Y(S).\label{eq:targetgain}
\end{align}
The absolute gain is bounded by $\norm{\psi_e^Y(S)}_{2,P'}$.
Both the gain and the norm use only the law of $(Y,Z)$ under $P'$.

\begin{proposition}[Propagation of a local wavelet]\label{prop:propagate}
For a local wavelet $\psi_e(S)$ and its propagated wavelet $\psi_e^Y(S)$,
\begin{align}
 Q_{S^+}(X)&=Q_S(X)\,e^{\psi_e(S)},\label{eq:ratiojoint}\\
 e^{\psi_e^Y(S)}
 &=\frac{\EE_{Q_S}[e^{\psi_e(S)}\mid Y,Z]}
         {\EE_{Q_S}[e^{\psi_e(S)}\mid Z]}.\label{eq:propagate}
\end{align}
\end{proposition}

\begin{proof}
The factorizations in \cref{eq:QS} for $S$ and $S^+$ differ only
at $v$. By \cref{eq:edgedetail}, the ratio of the new factor to the
old one is $e^{\psi_e(S)}$, proving \cref{eq:ratiojoint}.
Under $Q_S$ the conditional mean of the joint likelihood ratio
given $(Y,Z)$ is $Q_{S^+}(Y,Z)/Q_S(Y,Z)$. Given $Z$ alone, it is
$Q_{S^+}(Z)/Q_S(Z)$. Taking the quotient proves \cref{eq:propagate}.
\end{proof}

The ratio in \cref{eq:propagate} accounts for all retained paths to $Y$.
For example, consider the chain $X_1\to X_2\to Y$ with only $X_1$ observed.
Retaining only $X_2\to Y$ gives
\[
 \sum_{x_2} P(Y\mid x_2)P(x_2)=P(Y).
\]
The first propagated wavelet is zero. Restoring $X_1\to X_2$ replaces
$P(x_2)$ by $P(x_2\mid X_1)$ and recovers $P(Y\mid X_1)$.

Now allow a direct edge $X_1\to Y$ but keep the chain distribution,
with $I_P(Y;X_1)>0$. The direct edge alone gives the exact prediction
$P(Y\mid X_1)$. Adding $X_2\to Y$ changes the target table to
$P(Y\mid X_1,X_2)=P(Y\mid X_2)$. Since $X_1\to X_2$ is still absent,
the reduced network treats $X_2$ as independent of $X_1$. The prediction
reverts to $P(Y)$ and the gain under $P$ is $-I_P(Y;X_1)$.
\section{Target-connected \texorpdfstring{$M$}{M}-term approximation}\label{sec:construction}

\subsection{Backward construction and pruning}\label{sec:updates}
Start with $S=\varnothing$, $A(S)=\{y\}$ and $Q_S(x)=\prod_iP(x_i)$.
An omitted edge $e=(u,v)$ is on the \emph{frontier} if $v$ is active.
Adding $e$ preserves connectivity to $y$. Rebuild the table at $v$
by \cref{eq:cptconstruct}. If $u$ is new, its first table is its marginal
$P(x_u)$. Since each step activates at most one vertex, the active
network has at most $|S|+1$ tables, one per active vertex.

Along a given construction, write $\psi_t$ and $\psi_t^Y$ for
the local and propagated wavelets of the $t$th edge, computed from
the graph just before that step. The initial joint law is the product
of the marginals. For the edge set $S$ obtained after $m$ steps, the
logarithmic increments in \cref{eq:ratiojoint} and the successive
differences of the target approximations telescope,
\begin{align*}
 \log Q_S(X)&=\sum_i\log P(X_i)+\sum_{t=1}^m\psi_t,\\
 \log Q_S(Y\mid Z)&=\log P(Y)+\sum_{t=1}^m\psi_t^Y.
\end{align*}
Changing the order of addition can alter the individual wavelets,
but leaves both sums unchanged. For random forests the corresponding
selection orders a fixed collection of wavelets
\cite[Eqs.~(9)--(10)]{elishadekel2016}.

After deleting an edge, trace the remaining paths backward from
$y$. Discard all edges outside these paths. Rebuild every affected
table by \cref{eq:cptconstruct}, still using the weights from $P$.

\subsection{Best target-connected approximation}\label{sec:besttarget}
For an integer budget $M\ge0$, let $\sigma_M$ be the least predictive
error with at most $M$ retained edges,
\begin{equation}\label{eq:targetbest}
 \sigma_M=\min_{\substack{|S|\le M\\S\ \text{is }Y\text{-connected}}}
             \mathcal L(S).
\end{equation}
Every admissible set can be constructed by following its edges
backward from $y$. Thus an exhaustive search to depth $M$ attains
$\sigma_M$. Increasing $M$ cannot increase this minimum, even when
adding a particular edge makes the prediction worse.

When $P'$ is defined on all variables, the joint divergence bounds
the loss in \cref{eq:targetloss}. At zero budget the loss is explicit,
\[
 0\le\mathcal L(S)\le\Dv{P'}{Q_S},\qquad
 \sigma_0=I_{P'}(Y;Z)+\Dv{P'(Y)}{P(Y)}.
\]
For the bound, marginalize the joint divergence to $(Y,Z)$ and apply
the KL chain rule. For the equality, the empty graph predicts $Q_{\varnothing}(Y\mid Z)=P(Y)$.
Inserting $P'(Y)$ in the log ratio in \cref{eq:targetloss} gives the
expression for $\sigma_0$.
Retaining all paths to $y$ recovers $P(Y\mid Z)$.
Thus $\sigma_M=0$ at full budget if $P'=P$. For $P'\ne P$ a smaller
network may predict better.

\subsection{A lower bound from reachable observations}\label{sec:barrier}
The information lost by restricting prediction to $X_R$ admits a
simple characterization. For any positive predictor $q(Y\mid X_R)$,
inserting $P'(Y\mid X_R)$ in the log ratio yields
\begin{equation}\label{eq:informationprojection}
 \EE_{P'}\log\frac{P'(Y\mid Z)}{q(Y\mid X_R)}
 = I_{P'}(Y;Z\mid X_R)
   +\EE_{P'}\Dv{P'(Y\mid X_R)}{q(Y\mid X_R)}.
\end{equation}
Since $X_R$ is part of $Z$, the first term is just
$H_{P'}(Y\mid X_R)-H_{P'}(Y\mid Z)$. It measures what the remaining
observations tell us about $Y$ once $X_R$ is known.

\begin{theorem}[Lower bound for all completions]
\label{thm:barrier}
Suppose $S$ is $Y$-connected and $b=M-|S|$ edges remain available.
For this $S$, let $R_b$ consist of the observed vertices with
a directed path in $G$ of at most $b$ edges to $A(S)$, including
paths of length zero. For every $Y$-connected extension $S'$ with
$S\subseteq S'$ and $|S'|\le M$, we have
\begin{equation}\label{eq:barrier}
 \mathcal L(S')\ge I_{P'}(Y;Z\mid X_{R_b}).
\end{equation}
The bound is nondecreasing along the backward construction.
\end{theorem}

\begin{proof}
Follow a path in $S'$ from a connected observation to its first
vertex in $A(S)$. Every edge up to that vertex is new. Thus every
observation connected in $S'$ belongs to $R_b$. By \cref{eq:activefact}
the predictor under $Q_{S'}$ depends only on $X_{R_b}$. Applying
\cref{eq:informationprojection} to this predictor and using the
nonnegativity of KL divergence gives \cref{eq:barrier}.

Adding $(u,v)$ can enlarge $A(S)$ only by $u$. A path of at most
$b-1$ edges to $u$ extends by $(u,v)$ to a path of at most $b$
edges to the old active set. Thus the new reachable set is contained in the old one, and
$H_{P'}(Y\mid X_{R_b})$ can only increase.
\end{proof}

The bound can be loose when observations are individually reachable
but the remaining budget is insufficient to connect them jointly.

\subsection{Disconnection and distortion along backward construction}\label{sec:dd}
Let $A=A(S)$ be the active set and $R=R_0$ the observed vertices in $A$.

\begin{theorem}[Disconnection and distortion]\label{thm:dd}
For every $Y$-connected $S$,
\begin{equation}\label{eq:dd}
 \mathcal L(S)=I_{P'}(Y;Z\mid X_R)
   +\EE_{P'}\Dv{P'(Y\mid X_R)}{Q_S(Y\mid X_R)}.
\end{equation}
The first term measures the cost of losing observations. The
second measures the distortion in using those that remain. It
is bounded by the divergence on the active variables,
\[
 D_{\mathrm{act}}(S)=\Dv{P'(X_A)}{Q_S(X_A)}.
\]
With the retained parents ordered first at each vertex,
\begin{equation}\label{eq:distbound}
 D_{\mathrm{act}}(S)\le \Dv{P'}{P}
    +\sum_{i\in A}\sum_{k>|S_i|}\EE_{P'}\psi_{i,k}.
\end{equation}
\end{theorem}

\begin{proof}
By \cref{eq:activefact}, observations outside the active set are
independent of the active variables under $Q_S$. Hence
$Q_S(Y\mid Z)=Q_S(Y\mid X_R)$. Substituting this identity into
\cref{eq:targetloss} and applying \cref{eq:informationprojection}
gives \cref{eq:dd}. Marginalizing to $(Y,X_R)$ and applying the
KL chain rule bounds the distortion by $D_{\mathrm{act}}(S)$.

Restore all original incoming edges and tables at vertices outside
$A$ and denote the resulting law by $\widetilde Q$. The active set
is ancestral in this graph, so its marginal is unchanged. Since
all original tables outside $A$ have been restored, only discarded
wavelets at active vertices contribute to the sum in \cref{eq:prefixbound}.
Applying \cref{eq:prefixbound} to $\widetilde Q$ and marginalizing
to $X_A$ gives \cref{eq:distbound}.
\end{proof}

For $P'=P$ this last bound is the sum of the omitted local information
gains at active vertices,
\begin{equation}\label{eq:discard}
 C_{\mathrm{act}}(S)=\sum_{i\in A}I_P(X_i;X_{T_i}\mid X_{S_i})
 \le \sum_{i\in A}\sum_{k>|S_i|}\norm{\psi_{i,k}}_{2,P}.
\end{equation}
When $P'\ne P$, the discarded wavelets can have negative means.
Even with all ancestral edges present, $D_{\mathrm{act}}(S)$ can be
positive. Thus \cref{eq:distbound} would fail in general without $\Dv{P'}P$.

\begin{proposition}[One backward step]\label{prop:increment}
If adding a frontier edge $e=(u,v)$ connects a new observation $X_u$,
the disconnection term decreases by $I_{P'}(Y;X_u\mid X_R)$.
Otherwise it stays the same. The active divergence satisfies
\begin{equation}\label{eq:incrementact}
 D_{\mathrm{act}}(S^+)-D_{\mathrm{act}}(S)
 =-\EE_{P'}\psi_e(S)+\mathbf 1_{\{u\notin A\}}
 \EE_{P'}\Dv{P'(X_u\mid X_A)}{P(X_u)}.
\end{equation}
\end{proposition}

\begin{proof}
When $u$ is a newly connected observed vertex, the chain rule for
mutual information applied to the first term of \cref{eq:dd} gives
the stated decrease. Otherwise $R$ is unchanged.
If $u$ is inactive, first adjoin it at level zero with marginal
$P(X_u)$. The additional divergence in \cref{eq:incrementact} then
follows from the KL chain rule. Whether or not $u$ was already active,
the refinement changes only the table at $v$. By
\cref{eq:edgedetail}, its contribution to the change in active
divergence is $-\EE_{P'}\psi_e(S)$.
\end{proof}
For $P'=P$, adjoining a new $u$ adds $I_P(X_u;X_A)$ to the divergence.
The upper bound accounts for all parents of $u$ instead.
Thus \cref{eq:discard} changes by
\[
 C_{\mathrm{act}}(S^+)-C_{\mathrm{act}}(S)
 =-\EE_P\psi_e(S)+\mathbf 1_{\{u\notin A\}}I_P(X_u;\PA_u).
\]
The change in predictive loss itself is given by \cref{eq:targetgain}.

\subsection{Trees directed toward the target}\label{sec:tree}
Consider the ancestral graph consisting of $y$, its ancestors
and all edges between these vertices. This graph is an \emph{in-tree}
if each ancestor has a unique directed path to $y$.
On each path traced backward from $y$, mark the first observed
vertex, if any. Write $F$ for the set of marked vertices. For
$U\subseteq F$ let $E(U)$ be the set of edges on the paths from
$U$ to $y$, with $E(\varnothing)=\varnothing$.

\begin{theorem}[Best approximation on an in-tree]\label{thm:tree}
Let $S$ be $Y$-connected in an in-tree. Put $A=A(S)$ and $U=F\cap A$.
Then
\begin{equation}\label{eq:treepredictor}
 Q_S(X_A)=P(X_A),\qquad
 Q_S(Y\mid Z)=P(Y\mid X_U).
\end{equation}
Consequently,
\begin{equation}\label{eq:treeoptimal}
 \boxed{\displaystyle
 \sigma_M=\min_{\substack{U\subseteq F\\ |E(U)|\le M}}
 \left\{I_{P'}(Y;Z\mid X_U)
       +\EE_{P'}\Dv{P'(Y\mid X_U)}{P(Y\mid X_U)}\right\}.}
\end{equation}
For $P'=P$ this reduces to
\begin{equation}\label{eq:treeloss}
 \sigma_M=I_P(Y;Z)-
 \max_{\substack{U\subseteq F\\ |E(U)|\le M}} I_P(Y;X_U).
\end{equation}
\end{theorem}

\begin{proof}
First marginalize $P$ to the ancestral graph. Each component outside
$A$ is an upstream subtree attached by one
omitted edge to an active vertex. Distinct parents of the same vertex have disjoint
ancestral subtrees and hence are independent under $P$.
Summing out the omitted subtrees therefore averages over their
attaching parents with precisely the weights in \cref{eq:cptconstruct}. The resulting factors are the retained CPTs, proving the first identity.

By \cref{eq:activefact} it remains to condition on the connected
observations. Each of these outside $U$ has a vertex of $U$ on its
unique path to $y$. This vertex is a noncollider on the path,
so conditioning on $X_U$ screens off all such observations under
$P$ \cite{lauritzen1996,pearl1988}. This proves the second identity.

Now $E(U)\subseteq S$. Conversely, retaining $E(U)$ for any
$U\subseteq F$ activates exactly the observations in $U$.
Substituting \cref{eq:treepredictor} into \cref{eq:targetloss} and
applying \cref{eq:informationprojection} with $R=U$ gives the loss
for this choice of $U$. Minimizing over the feasible subsets of $F$
proves \cref{eq:treeoptimal}. For $P'=P$ the conditional divergence
vanishes. Since $X_U$ is part of $Z$, the chain rule gives
\[
 I_P(Y;Z\mid X_U)=I_P(Y;Z)-I_P(Y;X_U),
\]
which proves \cref{eq:treeloss}.
\end{proof}

For faithful $P$ (all conditional independences follow from the
graph \cite{spirtes2000}), exactness of every active marginal implies
the tree property. Otherwise some $u$ has two
children $v,w$ in the ancestral graph. Keep a path from $u$ through $v$ to $y$
and a path from $w$ to $y$. The omitted edge $u\to w$ implies
by the local Markov property that $X_w$ and $X_u$ are independent
given $X_{S_w}$ under $Q_S$. Faithfulness rules out this independence
under $P$ because $u$ and $w$ are adjacent.

The screening argument uses $P$. An observation screened off under
$P$ may still be informative under $P'$.

\begin{corollary}[Pruning a path]\label{cor:path}
On an in-tree let $U\subseteq F$, $u\in F\setminus U$, and compare $E(U)$ with
$E(U\cup\{u\})$. Along the backward extension all target details
vanish except possibly the last, which is
\begin{equation}\label{eq:treewavelet}
 \log\frac{P(Y\mid X_U,X_u)}{P(Y\mid X_U)}.
\end{equation}
The gain from retaining the additional path is its expectation
under $P'$. It is negative precisely when the increase in the
conditional divergence in \cref{eq:treeoptimal} exceeds
$I_{P'}(Y;X_u\mid X_U)$.
\end{corollary}

\begin{proof}
The intermediate vertices on the added path are unobserved, so the
set of connected marked vertices remains $U$ until the last step.
By \cref{eq:treepredictor}, the predictor remains $P(Y\mid X_U)$
until $X_u$ becomes connected, giving \cref{eq:treewavelet}.
Applying \cref{prop:gain} with $W=X_U$ and $X_v=Y$ proves the
assertion about the gain.
\end{proof}

For $P'=P$ the variables indexed by $F$ are independent since
their ancestral sets are disjoint. Thus $I_P(Y;X_u\mid X_U)=
I_P(X_u;Y,X_U)$ is nondecreasing in $U\subseteq F\setminus\{u\}$.
Hence $U\mapsto I_P(Y;X_U)$ is supermodular on subsets of $F$
\cite[Observation~3]{mishra2026}.

\subsection{When is refinement monotone?}\label{sec:monotone}

\begin{theorem}[Monotone refinement]\label{thm:monotone}
Let $P'=P$ and suppose the target and each ancestor have at least two possible values.
Then the ancestral graph is an in-tree if and only if
\[
 \mathcal L(S\cup\{e\})\le\mathcal L(S)
\]
for every positive $P$ factorizing over $G$, every choice of observed
ancestors, every $Y$-connected $S$ and every frontier edge $e$.
\end{theorem}

\begin{proof}
On an in-tree, let $U$ be the marked vertices connected by $S$.
Since $P'=P$, it follows from \cref{eq:targetloss,eq:treepredictor} that
$\mathcal L(S)=H_P(Y\mid X_U)-H_P(Y\mid Z)$.
Adding an edge can only enlarge $U$ and hence cannot increase the first entropy.

Conversely, fix an ancestral graph that is not an in-tree.
It suffices to exhibit one positive law and one choice of observations
for which a frontier addition increases the loss.
Two paths to $y$ separate at some $u$ and first rejoin at $w$. Their interiors
between $u$ and $w$ are disjoint. Label the predecessors of $w$ by
$a,b$ with $b\ne u$, since at most one segment is a single edge.
The cases $a=u$ and $w=y$ are included. Fix one continuation from $w$ to $y$.

First take binary variables. Start with a fair bit at $u$ and copy
it along the two segments to $a$ and $b$. At $w$ copy only $X_b$,
then continue copying to $y$. Independently flip each copy with probability
$1/4$. Ignore unused edges and give all other vertices independent
fair bits. This positive law factorizes over $G$.

Code bits as signs. In the product $X_aY$ the common sign $X_u$
cancels, leaving the product of independent flip signs, each of mean
$1/2$. Thus $X_a$ and $Y$ are fair with positive correlation, so
$I_P(Y;X_a)>0$.

Observe only $X_a$. Keep $(a,w)$ and the continuation to $y$.
The reconstructed table $P(X_w\mid X_a)$ and the unchanged subsequent
transitions give exactly $P(Y\mid X_a)$. Adding $(b,w)$ changes the
table to $P(X_w\mid X_a,X_b)=P(X_w\mid X_b)$. In the reduced graph
$b$ enters with its marginal, independently of $X_a$. Averaging over
$X_b$ gives $P(X_w)$ and hence the prediction $P(Y)$. The loss rises
from zero to $I_P(Y;X_a)$.

For larger alphabets split each ancestral state space, including that of
$Y$, into two nonempty classes. Given the bits, draw states independently
and uniformly in their classes. The states
reveal their bits, so the loss increase is unchanged. Take all other
variables independent and uniform.

\end{proof}

The same edge $(b,w)$ thus worsens prediction and strictly improves
the joint approximation. By \cref{prop:kl} the decrease in joint KL
divergence is $I_P(X_w;X_b\mid X_a)>0$, since for each value of $X_a$
both classes of $X_b$ are possible and give different laws for $X_w$.
Both strict inequalities persist under small perturbations of the
positive CPTs by continuity. If every variable in $G$ has at least
two possible values, almost every choice of the tables yields a law
faithful to $G$ \cite{meek1995}. Hence both strict inequalities
hold simultaneously for some faithful laws.

\subsection{Predictive error and wavelet norms}\label{sec:norms}

\begin{theorem}[Two-sided bounds on an in-tree]\label{thm:norms}
Let $P'=P$. From a $Y$-connected $S$ in an in-tree, add frontier edges
until all observations are connected. Let $m$ be the number added and
$\psi_t^Y$ the propagated wavelet of the $t$th addition.
If $B\ge 0$ bounds all $|\psi_t^Y|$ and $c(x)=\int_0^1(1-r)e^{-rx}\,dr$, then
\begin{equation}\label{eq:normbounds}
 \boxed{\displaystyle
 c(B)\sum_{t=1}^m\norm{\psi_t^Y}_{2,P}^2
 \ \le\ \mathcal L(S)\ \le\
 c(-B)\sum_{t=1}^m\norm{\psi_t^Y}_{2,P}^2.}
\end{equation}
One bound $B$ suffices for all starting graphs and all orders of addition.
\end{theorem}

\begin{proof}
Let $U_t$ be the marked vertices connected after $t$ further
steps, so $U_0=F\cap A(S)$. By the definition of the propagated
wavelet in \cref{sec:target} and \cref{eq:treepredictor} applied
before and after the $t$th addition,
$\psi_t^Y=\log[P(Y\mid X_{U_t})/P(Y\mid X_{U_{t-1}})]$.
Averaging over the values $\eta$ of $Y$ cancels the finer conditional probability,
\[
 \EE_P[e^{-\psi_t^Y}\mid X_{U_t}]
 =\sum_\eta P(\eta\mid X_{U_{t-1}})=1.
\]
Taylor's formula $e^{-x}-1+x=x^2c(x)$ now gives
$\EE_P\psi_t^Y=\EE_P[(\psi_t^Y)^2c(\psi_t^Y)]$.
Once all observations are connected, the predictor in
\cref{eq:treepredictor} is $P(Y\mid Z)$ and the final loss is zero.
Summing \cref{eq:targetgain} over the successive additions, we obtain
\[
 \mathcal L(S)=\sum_{t=1}^m\EE_P[(\psi_t^Y)^2c(\psi_t^Y)].
\]
Since $c$ is decreasing, this proves \cref{eq:normbounds}.
Each $P(\eta\mid X_{U_t})$ averages target CPT entries since
the observations are ancestral. Thus $B=-\log\min_{\eta,\pa_y}P(\eta\mid\pa_y)$ suffices.
\end{proof}

Choose one continuation for each feasible $S$ and a common bound $B$.
If $\widehat S$ minimizes the sum of squared norms, applying
\cref{eq:normbounds} to $\widehat S$ and to an optimal graph gives
\[
 \mathcal L(\widehat S)\le \frac{c(-B)}{c(B)}\,\sigma_M.
\]
The factor may be large for small conditional probabilities.

For $P'\ne P$ the same calculation gives
\begin{equation}\label{eq:change}
 \EE_{P'}\psi_t^Y
 =\EE_{P'}[(\psi_t^Y)^2c(\psi_t^Y)]+1-\EE_{P'}e^{-\psi_t^Y}.
\end{equation}
The last two terms need no longer cancel. A large wavelet can
therefore have negative gain on new data. Moreover, the final
predictor $P(Y\mid Z)$ may itself have positive loss.

\subsection{Backward search}\label{sec:algorithm}
Start with the empty graph. Score each visited $S$ and keep the best
at any depth. Stop expanding $S$ when $|S|=M$ or the bound in
\cref{eq:barrier} is at least the best loss so far. Otherwise visit
each unseen frontier extension using \cref{eq:cptconstruct,eq:targetgain}.
By \cref{sec:besttarget,thm:barrier} this attains $\sigma_M$, possibly
in exponential time. A zero target wavelet alone cannot justify stopping.

For $P'=P$, an alternative to inference in each candidate network
is to minimize the upper bound on predictive error obtained by combining
\cref{eq:dd}, \cref{eq:distbound} and \cref{eq:discard},
\begin{equation}\label{eq:defupper}
 I_P(Y;Z\mid X_R)+C_{\mathrm{act}}(S).
\end{equation}
This requires only the family marginals and $P(Y,Z)$. If $S$ minimizes
\cref{eq:defupper} and $S^\star$ minimizes predictive loss, then
\[
 \sigma_M\le\mathcal L(S)\le\sigma_M+C_{\mathrm{act}}(S^\star).
\]
Indeed, \cref{eq:defupper} at $S$ is at most its value at $S^\star$,
whose disconnection cost is at most $\sigma_M$.

\section{Pruning from data}\label{sec:discussion}

When few cases support each refined row, pooling can improve the local
estimate even for an informative parent (\cref{prop:gain}). Does this
improve prediction at the target?

Fix a DAG, choosing a representative if learning returns an equivalence
class \cite{chickering2002}. Fit a strictly positive $P$ to the training
sample, for instance by adding a positive pseudocount to each cell.
Compute the family marginals by variable elimination or junction tree inference
\cite{ankantextor2024,koller2009,lauritzenspiegelhalter1988}. Reconstruct
all candidates from these same marginals. Preserving predictions
need not preserve causal effects \cite{pearl2009,shpitserpearl2006}.

Let $P'$ be the empirical law of $n'$ independent and identically
distributed validation pairs $(y_j,z_j)$ of target and observed ancestor
values, drawn independently of the training sample.
By \cref{eq:targetloss} and the definition of conditional entropy,
\begin{equation}\label{eq:observed}
 \mathcal L(S)+H_{P'}(Y\mid Z)
 =-\frac{1}{n'}\sum_{j=1}^{n'}\log Q_S(y_j\mid z_j).
\end{equation}
The entropy is common to all candidates, so minimizing empirical
log loss minimizes $\mathcal L(S)$. Combining \cref{eq:barrier,eq:observed}
gives a lower bound of $H_{P'}(Y\mid X_{R_b})$ on the mean log loss of every completion.

For a single addition, the mean of the propagated wavelet is the
reduction in validation loss. Its root mean square measures the size of the change.
For a deletion, discard any branches that lose their path to $y$
and rebuild the affected tables. If $T$ denotes the remaining edge
set, \cref{eq:observed} shows that pruning lowers validation loss precisely when
\begin{equation}\label{eq:pruning}
 \frac1{n'}\sum_{j=1}^{n'}\log\frac{Q_S(y_j\mid z_j)}
                              {Q_T(y_j\mid z_j)}<0.
\end{equation}
The log ratio sums the propagated wavelets along any construction
from $T$ to $S$. For $S$ and $T$ fixed before validation, its sample mean
is an unbiased estimate of the expected gain from restoring the branch.
This need not hold for a branch selected on the same sample.

Greedy pruning selects the deletion that most reduces validation
loss and recomputes the gains on the same sample after each deletion.
The search in \cref{sec:algorithm} minimizes validation loss under the
edge budget. In either case, use a separate test sample to
assess the selected network.

Evaluating a local Bayesian Wavelet generally requires observations
of the child and its relevant parents. Once the tables are fitted,
the propagated wavelets allow an entire branch to be assessed from
the inputs and target alone, even when the intermediate variables
are unobserved.

\medskip
\noindent
The results of this paper have practical implications for the
construction and simplification of Bayesian networks. A natural
continuation of this work is to investigate, across a range of
real-world applications and datasets, to what extent Bayesian Wavelet
pruning can reduce network complexity while preserving or even
improving predictive accuracy.

\end{document}